\documentclass{article}
\usepackage[main, final]{neurips_2026}
\usepackage[utf8]{inputenc}
\usepackage[T1]{fontenc}
\usepackage{hyperref}
\usepackage{url}
\usepackage{booktabs}
\usepackage{amsfonts}
\usepackage{nicefrac}
\usepackage{microtype}
\usepackage{xcolor}
\usepackage{graphicx}
\usepackage{amsmath}
\usepackage{multirow}
\usepackage{wrapfig}

\title{Spike-SFT: Selective Parameter Enhancement and \\ Fusion for Efficient Spiking Neural Networks}

\author{%
\textbf{Xiubo Liang}$^{1}$,
\textbf{Jinxing Han}$^{1}$,
\textbf{Hongyi Duan}$^{1}$,
\textbf{Zhenxing Li}$^{1}$,\\
\textbf{Yuke Li}$^{2}$,
\textbf{Haoqi Zhu}$^{2}$,
\textbf{Yu Zhao}$^{1}$,
\textbf{Hongzhi Wang}$^{1,2}$%
\thanks{Corresponding author: \texttt{hongzhiwang@zju.edu.cn}}\\[4pt]
$^{1}$ School of Software Technology, Zhejiang University, Ningbo, China\\
$^{2}$ NetEase Yidun AI Lab, Hangzhou, China
}

\begin{document}

\maketitle

\begin{abstract}
    Spiking Neural Networks (SNNs) promise energy-efficient inference, but adapting large pre-trained SNNs to new tasks is expensive because BPTT memory and runtime scale with the number of simulation steps $T$. We observe that weights in pre-trained SNNs are strongly concentrated near zero, and under thresholded dynamics many such synapses are potentially low-impact. Based on this, we propose \textbf{Spike-SFT}, a two-stage adaptation framework. Stage~1 (\textbf{Selective Parameter Enhancement}, SPE) fine-tunes only a small-magnitude subset via masked updates with low-rank regularization, progressive re-selection, and sparse-gradient storage, reducing memory while maintaining competitive accuracy. Stage~2 (\textbf{PickIt}) fuses multiple SPE-adapted models by alignment and interference-aware delta merging with spike-statistics calibration, yielding a single merged model without extra inference modules. Across several SNN backbones and benchmarks, Spike-SFT offers a favorable accuracy--cost trade-off, improving fine-tuning efficiency while retaining strong accuracy, and enabling single-checkpoint weight-space fusion via PickIt.
\end{abstract}

\section{Introduction}
\label{sec:introduction}

\begin{figure*}[t]
    \centering
    \includegraphics[width=0.94\linewidth]{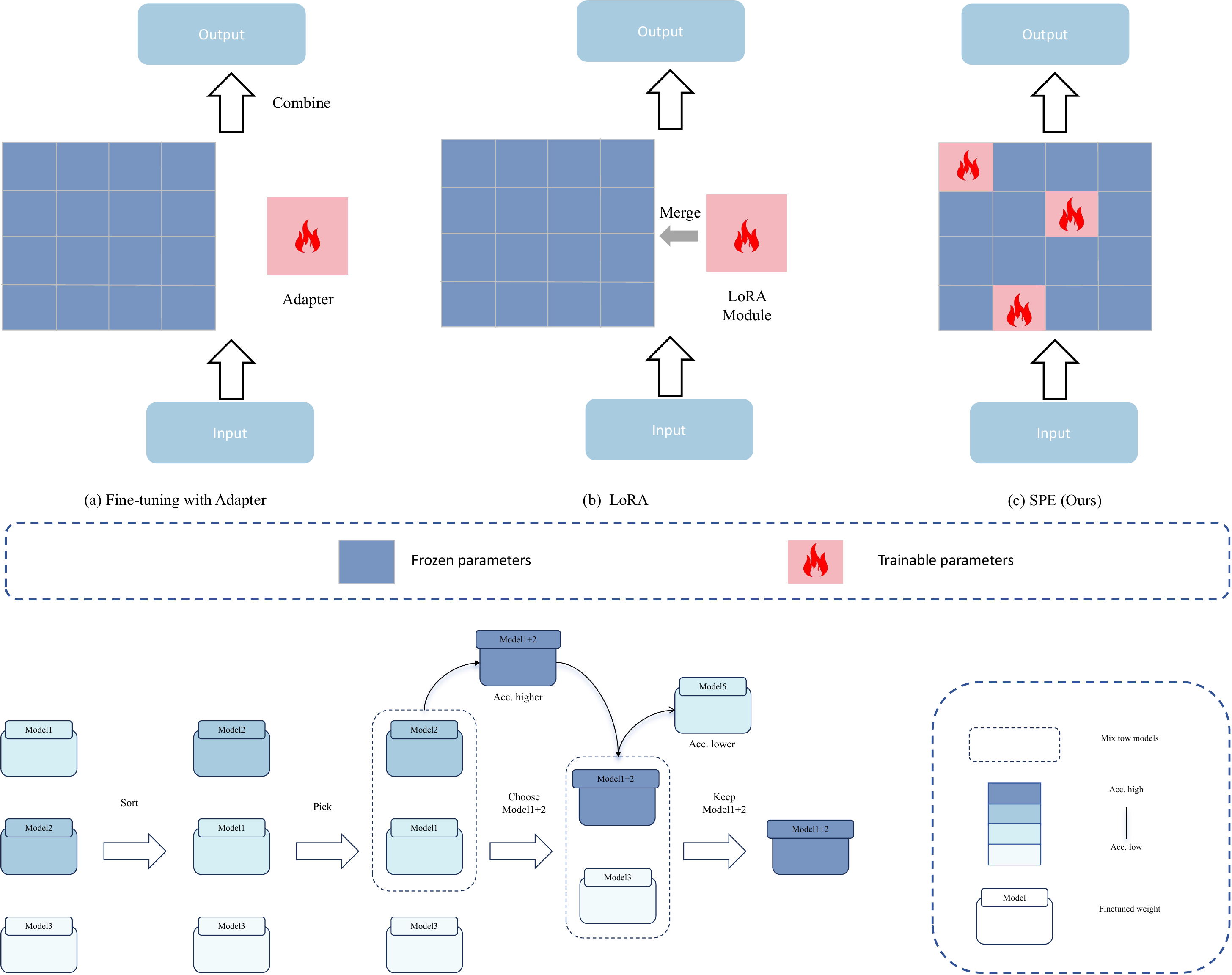}
    \caption{
    Overview of Spike-SFT.
    \textbf{Top:} comparison between Adapter, LoRA, and SPE in terms of frozen and trainable parameters.
    \textbf{Bottom:} PickIt fusion workflow for merging multiple SPE-adapted models.
    }
    \label{fig:pickit}
\end{figure*}

Spiking Neural Networks (SNNs) represent information with temporally sparse spike trains and compute through event-driven synaptic dynamics, offering a promising path toward energy-efficient inference on neuromorphic hardware \cite{sew, spikformer, spikedriven}.
With increasingly large SNN backbones and the emergence of pre-trained checkpoints, fine-tuning SNNs for downstream tasks has become a practical necessity.
However, SNN fine-tuning is expensive: backpropagation-through-time (BPTT) scales memory and runtime with the number of simulation steps $T$, and full fine-tuning additionally requires storing dense gradients and optimizer states for all parameters.
Moreover, downstream adaptation is rarely a one-shot procedure---it is common to run multiple fine-tuning jobs and keep only the best checkpoint, discarding complementary knowledge learned by other runs.

This paper tackles two coupled questions: \emph{(i)} how can we adapt large pre-trained SNNs to new tasks with substantially lower training memory and time, and \emph{(ii)} how can we consolidate multiple fine-tuned SNNs into a single model without increasing inference cost?
We propose \textbf{Spike-SFT}, a two-stage framework that addresses both.
Our starting point is an empirical observation: examined layers of pre-trained spike-driven SNNs exhibit a strong concentration of weights near zero (Appendix Fig.~\ref{fig:zhengtai}).
Under thresholded spiking dynamics, some such near-zero synapses may be weakly expressed, suggesting low-cost adaptation candidates whose influence depends on spike activity and membrane threshold margins (Sec.~\ref{sec:motivation}).

\textbf{Stage 1: Selective Parameter Enhancement (SPE).}
SPE performs parameter-efficient fine-tuning (PEFT) by updating only a masked subset of near-zero weights, together with progressive re-selection and low-rank regularization (Sec.~\ref{sec:spe}).
Crucially, SPE implements an unstructured sparse-gradient backpropagation that stores gradients and optimizer states only for the selected coordinates, directly reducing training memory under BPTT.

\textbf{Stage 2: PickIt-based model fusion.}
Given multiple SPE-adapted models, PickIt fuses them in weight space into a single merged model without additional inference modules (Sec.~\ref{sec:pickit_fusion}).
Within a domain, PickIt uses the same greedy selection loop depicted in Fig.~\ref{fig:pickit} but replaces naive weight averaging with an interference-aware delta merger that filters conflicting and low-signal updates before aggregation.
Across domains, PickIt additionally addresses permutation mismatch by parameter alignment and stabilizes spiking dynamics via spike-statistics calibration, mitigating activation-scale shifts after merging.

We evaluate Spike-SFT on competitive SNN backbones across both static-image and event-stream datasets, and further study cross-domain fusion on DomainNet (Sec.~\ref{sec:experiments}).
Across settings, SPE matches or closely approaches full fine-tuning while substantially reducing training time and GPU memory (Tab.~\ref{tab:extended_comparison}).
PickIt further improves robustness in intra-domain fusion and yields balanced performance in cross-domain fusion (Tabs.~\ref{tab:intra_domain_fusion},~\ref{tab:cross_domain_fusion}). In summary, the main contributions of this paper are:
\begin{itemize}
    \item We identify a consistent near-zero weight concentration in large pre-trained spike-driven SNNs and motivate exploiting low-magnitude parameters for downstream adaptation.
    \item We propose SPE, a memory-efficient PEFT method for SNNs that updates only selected near-zero parameters, combines progressive re-selection with low-rank regularization, and uses sparse-gradient storage to reduce BPTT memory (Sec.~\ref{sec:spe}).
    \item We develop PickIt, a training-free fusion procedure that merges multiple SPE-adapted models into a single model using interference-aware delta merging, cross-domain alignment, and spike-stable calibration, without additional inference modules (Sec.~\ref{sec:pickit_fusion}).
    \item We provide extensive evaluations across backbones and datasets, reporting both accuracy and practical training costs to quantify gains in large-scale SNN adaptation (Sec.~\ref{sec:experiments}).
\end{itemize}
\section{Related Work}
\label{sec:related}

\subsection{Spiking Neural Network Training}
Training algorithms for SNNs are broadly categorized into unsupervised and supervised approaches.
Unsupervised learning, inspired by biological plasticity, includes Hebbian learning \cite{hebb} and Spike-Timing-Dependent Plasticity (STDP) \cite{STDP}.
Supervised learning is further divided into indirect and direct methods.
Indirect methods such as ANN-to-SNN conversion \cite{ANN2SNN1,ANN2SNN2,ANN2SNN3} train an ANN first and then convert it into an SNN; while conceptually simple, conversion often requires careful tuning of SNN-specific hyperparameters and may incur accuracy loss.
Direct supervised methods enable end-to-end optimization of SNNs using surrogate gradients, evolving from early methods like SpikeProp \cite{spikeprop} to more general approaches such as STBP \cite{STBP}.
A key recent concern is that surrogate gradients may destroy the intrinsic sparsity of spike-based computation; recent work proposes maintaining sparsity during training by masking surrogate gradients and using temporally weighted decoding, improving generalization across architectures and datasets \cite{li2024msg}.
Recent work examines SNN thresholds, calibration, and membrane-state consistency \cite{liu2025deeptage,yan2025tmc,ding2025ensemble}. In continuous-control reinforcement learning, Proxy Target shows that discrete spikes complicate ANN-designed target-network updates \cite{xu2025proxytarget}.

Alongside algorithmic advances, large-scale SNN architectures have rapidly evolved toward Transformer-style backbones.
SpikingResformer bridges multi-stage ResNet-style inductive biases with spiking self-attention and reports strong ImageNet performance with few time steps \cite{shi2024spikingresformer}.
More recently, SpiLiFormer introduces a lateral-inhibition inspired design to suppress irrelevant contexts in spiking attention and reports consistent gains across both frame-based and event-based benchmarks \cite{zheng2025spiliformer}. Beyond these visual benchmarks, Signal-SGN models skeleton sequences using spiking graph convolutions and temporal-frequency features \cite{zheng2025signalsgn}.
In parallel, as SNN models scale, the community is beginning to explore pre-training then fine-tuning for SNNs: a recent NeurIPS workshop paper demonstrates self-supervised pre-training by contrasting paired events and frames, enabling transferable representations for downstream event-based classification \cite{singhal2024ssl_snn}.
These trends motivate our focus on efficient fine-tuning and stable fusion of multiple large pre-trained SNN checkpoints.

\subsection{Parameter-Efficient Fine-Tuning}
PEFT methods adapt large pre-trained models efficiently by updating only a small subset of parameters or by adding lightweight trainable modules.
They are commonly grouped into: (i) Additive Fine-tuning (AFT), which inserts external modules such as Adapters \cite{houlsby2019parameter,pfeiffer2020adapterfusion,chen2022adaptformer,lei2023conditional,edalati2022krona}; (ii) Reparameterized Fine-tuning (RFT), which learns structured updates (e.g., LoRA) that can be merged back into weights for low-latency inference \cite{hu2021lora,valipour2022dylora,zhang2023adalora}; and (iii) Selective Fine-tuning (SFT), which updates a sparse subset of original parameters while freezing the rest \cite{guo2020diffpruninig,liao2023pafi,ansell2021Lt-sft}.
A practical bottleneck of many SFT variants is that they still require dense gradient computation/optimizer states before sparsification.
PaFi \cite{liao2023pafi}, SHiRA \cite{bhardwaj2024shira}, and NanoAdam \cite{zhou2025nanoadam} examine magnitude-based selection, sparse adapter fusion, and dynamic small-weight tuning, respectively, in complementary model settings.

Very recent PEFT research has revisited selective updates from the optimization and representation perspective.
SparseGrad selectively sparsifies MLP-layer gradients to reduce memory while remaining competitive with strong PEFT baselines \cite{chekalina2024sparsegrad}.
For structured adapters, SeLoRA improves LoRA by spectral re-parameterization to reduce redundancy and boost performance under tighter parameter budgets \cite{cheng2025selora}, and Kron-LoRA explores Kronecker-structured factorization combined with low-rank compression for further parameter reductions \cite{shen2025kronlora}.
Our Spike-SFT framework is closest in spirit to selective fine-tuning: it selects low-magnitude synaptic coordinates, but crucially addresses SNN-specific memory constraints via a dedicated backpropagation strategy tailored to spike dynamics.

\subsection{Model Merging and Weight-Space Fusion}
Model merging aims to combine multiple fine-tuned experts into a single model without additional gradient-based training, enabling multi-task or cross-domain generalization.
Classic lines include ensembling/model soups \cite{modelsoup}, task-vector arithmetic \cite{git}, and training-free interference-aware fusion such as ZipIt \cite{zipit}. Nowadays, the focus has shifted toward explicitly mitigating interference and localizing task information.
EMR-Merging proposes a tuning-free pipeline that elects a unified model and attaches extremely lightweight task-specific masks/rescalers to better match each expert \cite{huang2024emr}.
TALL-masks show that different tasks often rely on largely non-overlapping parameter supports; building on this, Consensus Merging removes ``catastrophic'' weights that harm fusion quality \cite{wang2024consensus}.
TIES-Merging trims small updates and elects coordinate-wise signs before merging sign-consistent values \cite{yadav2023ties}.
DELLA-Merging further reduces destructive interference via magnitude-based sampling and stochastic pruning during task-vector fusion \cite{deep2024}.
Optimization-based views also emerged: APGD formulates multi-task merging as constrained optimization solved by adaptive projective gradient descent \cite{wei2025apgd}, while RegMean++ extends regression-based merging by incorporating cross-layer dependencies for better effectiveness and generalization \cite{nguyen2025regmeanpp}.

\section{Method}
\label{sec:method}

\subsection{Motivation: Low-Magnitude Synapses in SNNs}
\label{sec:motivation}

Our empirical analysis of pre-trained spike-driven SNNs reveals a concentration pattern in the examined layers: the weight tensors exhibit a pronounced concentration around zero (see Fig.~\ref{fig:zhengtai}). To understand the implication of this distribution, we consider the dynamics of a LIF neuron, where each synapse contributes an incremental drive $\Delta u_i[t]=w_{ij} x_j[t]$ to the membrane potential. When the absolute weight $|w_{ij}|$ is negligible, this input contributes minimally to the membrane potential accumulation, not necessarily triggering a threshold crossing. Consequently, under the event-driven dynamics of SNNs, these abundant near-zero connections may be low-impact.

More concretely, when $x_j[t]\in\{0,1\}$ denotes the pre-synaptic spike, the maximal cumulative drive contributed by a single synapse over $T$ steps is bounded by
$
\sum_{t=1}^{T} |w_{ij}x_j[t]| \le |w_{ij}| \sum_{t=1}^{T} x_j[t] \le |w_{ij}|T.
$
With typical firing rate $r_j=\frac{1}{T}\sum_t x_j[t]$, the expected drive scales as $|w_{ij}|\,r_jT$.
Thus, when $|w_{ij}|\,r_jT$ is far below the effective threshold margin, the connection may have limited impact, subject to leak and threshold proximity (Appendix~\ref{app:conditional_synapse}).
This motivates selecting trainable parameters from the near-zero population and allocating adaptation capacity to update a selected fraction of these synapses.

We identify these weak connections as candidates for task adaptation. Modifying large-magnitude weights risks perturbing the established firing pathways, potentially destabilizing the pre-trained knowledge representations. In contrast, selectively strengthening specific near-zero synapses allows the network to adapt spike routing pathways for task-specific adaptation, while simultaneously leaving most pre-trained weights unchanged. This insight motivates our proposed framework, Spike-SFT, which operates in two stages: (i) updating a sparse subset of low-magnitude parameters (Stage~1, SPE), and (ii) fusing multiple adapted models into a unified weight set without additional inference modules (Stage~2, PickIt). We further evaluate this selection principle by comparing it against random and magnitude-based strategies in Sec.~\ref{sec:experiments}.

\subsection{Selective Parameter Enhancement (SPE)}
\label{sec:spe}

The first stage of Spike-SFT is SPE, a memory-efficient fine-tuning strategy tailored for the sparse dynamics of SNNs. 
SPE operates on the premise of adapting low-magnitude synapses---connections with near-zero weights that may have limited current impact but possess the potential to form new, task-specific spike pathways without disrupting the pre-trained knowledge representations.

\subsubsection{Parameter Selection and Masking}
Given a pre-trained weight tensor $P_0$, we identify potentially effective parameters by constructing a binary mask $M$ based on a magnitude threshold $\theta_t$:
\begin{equation}
M_{ij} = \begin{cases}
1 & \text{if } |(P_0)_{ij}| < \theta_t, \\
0 & \text{otherwise}.
\end{cases}
\label{eq:mask_selection}
\end{equation}

In practice, we set $\theta_t$ per layer to control a fixed trainable ratio $p$:
\begin{equation}
\theta_t^{(l)} = \mathrm{Quantile}\big(|P_0^{(l)}|,\, p\big),
\qquad
\frac{\|M^{(l)}\|_0}{|P_0^{(l)}|}\approx p,
\label{eq:layerwise_quantile}
\end{equation}
which selects the bottom-$p$ fraction of weights by magnitude within each layer and avoids scale-mismatch across layers.

In LIF-based SNNs, spikes are generated only when the membrane potential crosses a threshold. Synapses with negligible weights ($|w| \approx 0$) contribute minimally to this accumulation, which can limit their direct effect on membrane accumulation. Modifying these weights may reduce interference: it avoids perturbing the dominant pathways (large weights) that encode the foundational knowledge, while allowing the optimization process to update task-specific pathways.

\subsubsection{Sparse Gradient Update with Low-Rank Constraint}
During fine-tuning, updates are strictly confined to the masked subset via $\nabla P_{\text{trainable}}=\nabla P\odot M$.
To encourage structured adaptation and suppress high-frequency/noisy updates that may destabilize spiking dynamics, we regularize the masked update $\Delta^{(l)} = P^{(l)}-P_0^{(l)}$ with a nuclear-norm penalty:
\begin{equation}
\mathcal{L}_{\text{total}} = \mathcal{L}_{\text{task}} + \eta \sum_{l} \big\| \text{Mat}(\Delta^{(l)}\odot M^{(l)}) \big\|_*.
\label{eq:rank_regularization}
\end{equation}
Here $\|\cdot\|_*$ is the nuclear norm and $\text{Mat}(\cdot)$ reshapes the tensor to 2D.
In implementation we approximate the nuclear norm with truncated (or randomized) SVD, and can compute it at a lower frequency (e.g., every few iterations) to keep overhead small.

\subsubsection{Progressive Parameter Adjustment}
A fixed mask may waste budget on coordinates that either (i) quickly grow and start behaving like strong pre-trained synapses, or (ii) remain near-zero and fail to absorb task information.
PPA therefore performs a one-shot re-selection at an intermediate time $t=\gamma T_{\text{train}}$ (we use $\gamma=0.5$ unless stated otherwise).
Specifically, we (1) keep a subset of currently trainable weights that are still close to zero, and (2) refill the remaining budget with additional near-zero weights from the frozen pool to maintain the same trainable ratio $p$:
\begin{equation}
\mathcal{I}\leftarrow \textsc{Bottom}\big(|P|,\,p\big),
\qquad
v \leftarrow P[\mathcal{I}],
\label{eq:ppa_reselect}
\end{equation}
where \textsc{Bottom} selects bottom-$p$ coordinates by magnitude (layer-wise).
After re-selection, we re-pack the trainable vector $v$ and restart (or remap) optimizer states on the new index set; cumulative support may exceed $p$.
This ``budget recycling'' encourages SPE to continuously allocate capacity to low-impact coordinates and form new spike-routing pathways.

\subsubsection{Memory-Efficient Unstructured Backpropagation}
Naive masked fine-tuning still allocates dense optimizer states (and often dense gradient buffers) for all parameters, which is costly under BPTT.
SPE re-parameterizes the trainable subset as a flat vector $v\in\mathbb{R}^{|\mathcal{I}|}$, where $\mathcal{I}=\{k\mid M_k=1\}$ indexes masked coordinates.
The effective weight is constructed on-the-fly by scattering $v$ into frozen weights:
\begin{equation}
P = P_{\text{frozen}} + \mathrm{Scatter}_{\mathcal{I}}(v).
\end{equation}
Autograd then tracks gradients for $v$ as the only leaf parameter, so persistent memory for gradients and optimizer states scales with $|\mathcal{I}|$ rather than $|P|$.
For AdamW, this reduces parameter-side memory from storing $\{P,\nabla P,m,v\}$ at full size to storing $\{v,\nabla v,m_v,v_v\}$ for active coordinates (plus frozen $P$).
Note that BPTT activation/state memory (scaling with simulation steps $T$) is orthogonal; SPE primarily reduces the parameter-side component; measured peak savings also reflect backward workspaces.

\subsection{PickIt-based Model Fusion}
\label{sec:pickit_fusion}

The second stage of Spike-SFT leverages PickIt to fuse multiple SPE-adapted models into a single functional unit. Crucially, this fusion operates entirely in the weight space, aggregating knowledge from diverse models without adding inference-time branches or modules. 

\subsubsection{Intra-Domain Fusion}
When fusing models fine-tuned on the same domain, directly averaging full weights is unnecessarily noisy because most coordinates do not carry consistent task-relevant updates.
We therefore represent each SPE model as a task delta relative to the shared pre-trained initialization $W_0$:
$W_i' = W_0 + \Delta_i$.
We maintain a selected set $\mathcal{S}$ (initialized by the best validation model) and greedily test adding a candidate $i$ by recomputing a merged delta:

\begin{equation}
\Delta_{\text{pool}} \leftarrow \mathcal{M}_{\text{CF}}\!\left(\{\Delta_j\}_{j\in\mathcal{S}\cup\{i\}};\{a_j\}\right),
\label{eq:intra_domain_merge}
\end{equation}
\begin{equation}
W_{\text{pool}} = W_0 + \Delta_{\text{pool}}.
\label{eq:intra_domain_reconstruct}
\end{equation}

Recent training-free merging methods identify interference as the dominant failure mode, and mitigate it by (i) dropping low-signal updates (magnitude-based sampling / pruning) and (ii) eliminating ``selfish/catastrophic'' coordinates via mask agreement, before averaging.
We implement a compact version that is compatible with SNN fusion and keeps architectural overhead at zero.
For each layer, we keep only the top-$\tau$ fraction (by $|\Delta_j|$), excluding zero deltas, as a deterministic proxy of magnitude-based sampling, forming masks $M_j\in\{0,1\}^{d}$.
Only positive-weight experts count toward $\kappa$. We then compute a support mask $M_{\text{cons}}=\mathbf{1}(\sum_j M_j\ge \kappa)$ (at least half, $\kappa=\lceil|\mathcal{S}|/2\rceil$) and an elected sign
$ s=\mathrm{sign}(\sum_j a_j\, M_j\odot\mathrm{sign}(\Delta_j)) $.
The merged delta is
\begin{equation}
\begin{aligned}
C_j &= M_j\odot\mathbf{1}\!\left[s\neq0,\ \mathrm{sign}(\Delta_j)=s\right],\\
\mathcal{M}_{\text{CF}}(\{\Delta_j\};\{a_j\})
&= M_{\text{cons}}\odot
\frac{\sum_j a_j\, C_j\odot\Delta_j}{\sum_j a_j\, C_j+\epsilon},
\end{aligned}
\label{eq:cf_merge}
\end{equation}
where $\epsilon$ avoids division by zero; ties yield zero. In practice, we fix $\tau$ (e.g., 0.1) and use uniform $a_j$ in same-domain pools. At endpoints, the sole expert is returned untrimmed.

\subsubsection{Cross-Domain Alignment and Calibration}
Fusing models from different domains is harder because permutation invariance and cross-domain conflicts amplify interference.
We keep the same three-step structure (align $\rightarrow$ merge $\rightarrow$ calibrate), but replace naive linear interpolation by interference-aware delta merging.

\textbf{1. Parameter alignment (activation-guided).}
We solve a linear assignment problem with the Jonker--Volgenant algorithm \cite{JV} to obtain a permutation $\Pi$ and aligned weights $W_{B'}=\Pi W_B$.
To improve robustness across domains, we compute the assignment cost on a small calibration set using channel-wise activation (or membrane-potential) correlations, rather than raw weight similarity.

\textbf{2. Interference-aware delta merging.}
Let $W_A=W_0+\Delta_A$ and define $\Delta_{B'}=W_{B'}-W_0$ after alignment; the latter need not remain sparse.
We form the merged model by a conflict-filtered delta merge with weights $a_A=\alpha$ and $a_B=1-\alpha$:
\begin{equation}
W_{\text{merged}} = W_0 + \mathcal{M}_{\text{CF}}\big(\{\Delta_A,\Delta_{B'}\};\{\alpha,1-\alpha\}\big).
\label{eq:cross_domain_interpolate}
\end{equation}

\begin{table*}[t]
\centering
\caption{Performance and Efficiency Comparison on Static Image and Event Stream Datasets. Params (Trainable parameter percentages) for PEFT methods (e.g., SNN LoRA, SPE) vary across architectures due to differing total parameter counts and specific method configurations (e.g., LoRA rank).}
\label{tab:extended_comparison}
\scalebox{0.79}{ 
\begin{tabular}{@{}llccccccc@{}}
\toprule
Architecture & Method & Params & \multicolumn{2}{c}{Static Image Datasets (\%)} & \multicolumn{2}{c}{Event Stream Datasets (\%)} &Time & Memory \\
\cmidrule(lr){4-5} \cmidrule(lr){6-7}
& & (\%) & CIFAR-10 & CIFAR-100 & DVS-CIFAR10 & DVS128 & (min) & (GB) \\
\midrule
\multirow{6}{*}{SEW-ResNet} & FFT & 100.00 & 95.23 & 76.58 & 74.12 & 97.29 & 121 & 10.54 \\
& SNN LoRA & 5.01 & 94.87 & 75.91 & 73.86 & 96.93 & 102 & 6.21 \\
& SNN Adapter & 6.08 & 94.71 & 75.67 & 73.74 & 96.81 & 107 & 6.83 \\
& Random SFT & 5.09 & 90.12 & 68.34 & 68.57 & 92.16 & 116 & 10.07 \\
& Magnitude SFT & 5.03 & 92.56 & 71.47 & 70.21 & 94.08 & 119 & 10.18 \\
& \textbf{SPE (Ours)} & \textbf{5.06} & \textbf{95.19} & \textbf{76.43} & \textbf{74.08} & \textbf{97.17} & \textbf{93} & \textbf{5.29} \\
\midrule
\multirow{6}{*}{QKFormer} & FFT & 100.00 & 96.57 & 85.81 & 86.23 & 98.52 & 151 & 12.01 \\
& SNN LoRA & 6.03 & 96.18 & 85.17 & 86.04 & 98.41 & 132 & 7.05 \\
& SNN Adapter & 7.01 & 96.04 & 84.92 & 85.91 & 98.37 & 137 & 8.51 \\
& Random SFT & 6.02 & 91.81 & 78.03 & 80.16 & 94.89 & 146 & 11.52 \\
& Magnitude SFT & 6.04 & 93.58 & 80.27 & 82.31 & 96.19 & 149 & 11.64 \\
& \textbf{SPE (Ours)} & \textbf{6.07} & \textbf{96.48} & \textbf{85.76} & \textbf{86.18} & \textbf{98.58} & \textbf{117} & \textbf{6.57} \\
\midrule
\multirow{6}{*}{Spike-driven} & FFT & 100.00 & 94.51 & 75.04 & 72.08 & 96.01 & 111 & 9.51 \\
& SNN LoRA & 4.02 & 94.13 & 74.37 & 71.52 & 95.54 & 91 & 5.53 \\
& SNN Adapter & 5.07 & 94.09 & 74.16 & 71.38 & 95.42 & 67 & 6.09 \\
& Random SFT & 4.01 & 89.06 & 67.09 & 66.53 & 91.05 & 106 & 9.02 \\
& Magnitude SFT & 4.09 & 91.52 & 70.01 & 69.04 & 93.07 & 109 & 9.24 \\
& \textbf{SPE (Ours)} & \textbf{4.03} & \textbf{94.49} & \textbf{74.81} & \textbf{71.97} & \textbf{95.98} & \textbf{53} & \textbf{4.56} \\
\midrule
\multirow{6}{*}{Spike-driven v2} & FFT & 100.00 & 95.02 & 76.03 & 73.51 & 96.84 & 117 & 10.06 \\
& SNN LoRA & 4.54 & 94.68 & 75.37 & 72.95 & 96.31 & 97 & 6.02 \\
& SNN Adapter & 5.56 & 94.54 & 75.12 & 72.78 & 96.27 & 73 & 6.54 \\
& Random SFT & 4.58 & 89.57 & 68.01 & 67.89 & 91.52 & 113 & 9.57 \\
& Magnitude SFT & 4.51 & 92.09 & 71.03 & 69.87 & 93.54 & 115 & 9.71 \\
& \textbf{SPE (Ours)} & \textbf{4.59} & \textbf{94.91} & \textbf{75.89} & \textbf{73.46} & \textbf{96.78} & \textbf{58} & \textbf{5.03} \\
\midrule
\multirow{6}{*}{Spikformer} & FFT & 100.00 & 96.01 & 84.06 & 85.58 & 98.09 & 141 & 11.02 \\
& SNN LoRA & 5.57 & 95.63 & 83.38 & 85.02 & 97.51 & 123 & 6.55 \\
& SNN Adapter & 6.54 & 95.59 & 83.19 & 84.83 & 97.46 & 127 & 8.03 \\
& Random SFT & 5.58 & 90.52 & 76.07 & 78.01 & 93.04 & 136 & 10.59 \\
& Magnitude SFT & 5.52 & 92.54 & 79.03 & 81.06 & 95.07 & 139 & 10.71 \\
& \textbf{SPE (Ours)} & \textbf{5.51} & \textbf{95.98} & \textbf{83.81} & \textbf{85.49} & \textbf{97.92} & \textbf{68} & \textbf{5.21} \\
\midrule
\multirow{6}{*}{Spikformer v2} & FFT & 100.00 & 96.89 & 86.21 & 86.87 & 98.83 & 161 & 12.56 \\
& SNN LoRA & 6.52 & 96.41 & 85.59 & 86.32 & 98.35 & 143 & 7.51 \\
& SNN Adapter & 7.53 & 96.38 & 85.31 & 86.14 & 98.21 & 147 & 9.08 \\
& Random SFT & 6.51 & 91.57 & 78.52 & 80.53 & 94.57 & 156 & 12.04 \\
& Magnitude SFT & 6.58 & 93.81 & 81.56 & 83.09 & 96.52 & 159 & 12.27 \\
& \textbf{SPE (Ours)} & \textbf{6.59} & \textbf{96.71} & \textbf{86.09} & \textbf{86.78} & \textbf{98.71} & \textbf{78} & \textbf{5.83} \\
\bottomrule
\end{tabular}
} 
\end{table*}

\textbf{3. Spike-statistics calibration for membrane stability.}
Even after conflict filtering, merging may shift the activation scale.
We therefore keep a data-light calibration step (no training): for each layer, estimate $\sigma_A=\mathrm{std}(X_A)$, $\sigma_{B'}=\mathrm{std}(X_{B'})$, and $\rho=\mathrm{Corr}(X_A,X_{B'})$ on the calibration set, and rescale the merged pre-activations by
\begin{equation}
\beta =
\frac{\alpha\sigma_A + (1-\alpha)\sigma_{B'}}
{\sqrt{\alpha^2\sigma_A^2 + (1-\alpha)^2\sigma_{B'}^2 + 2\alpha(1-\alpha)\rho\,\sigma_A\sigma_{B'}}}.
\label{eq:variance_correction}
\end{equation}
This aims to restore membrane-potential dynamic range and mitigate diminished spiking.
Eq.~(\ref{eq:variance_correction}) follows by matching the variance of the linearly interpolated pre-activation
$\mathrm{Var}(\alpha X_A+(1-\alpha)X_{B'})$ (which expands with correlation $\rho$) to the desired convex combination
$\alpha\sigma_A+(1-\alpha)\sigma_{B'}$; detailed derivation is provided in the appendix \ref{Variance Problem Definition}.

\section{Experiments}
\label{sec:experiments}

\subsection{SPE: Accuracy and Training Efficiency}

Tab.~\ref{tab:extended_comparison} reports accuracy and training cost across static-image and event-stream datasets.
Across backbones, \textbf{SPE} achieves accuracy comparable to full fine-tuning while training only about 4--7\% of parameters at a time.
Compared to FFT, SPE consistently reduces peak GPU memory and often shortens training time, consistent with storing gradients and optimizer states only for the sparse trainable subset, alongside reduced backward workspaces (Appendix~\ref{app:additional_results}).
Under the same parameter budget, random and largest-magnitude SFT baselines are substantially worse, indicating that our small-magnitude selection criterion is useful for adaptation.

\subsection{PickIt: Model Fusion Evaluation}

\begin{figure*}[t]
    \centering
    \includegraphics[width=\linewidth]{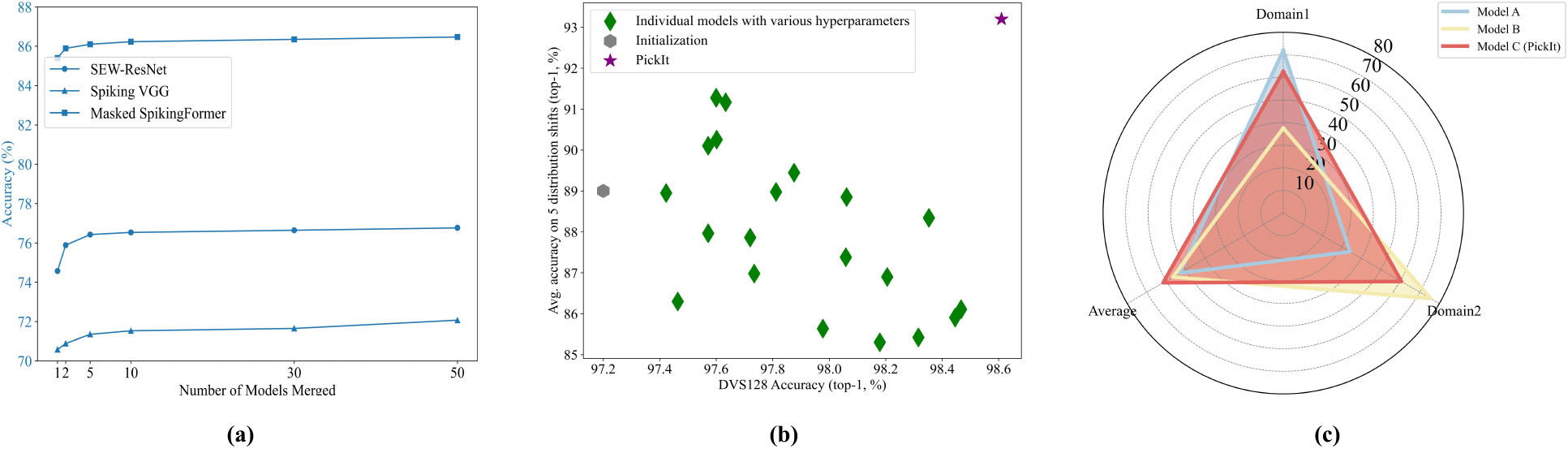}
    \caption{Experimental results visualizations. (a) Relationship between the number of models merged and accuracy for different architectures (SEW-ResNet, Spiking VGG, and Masked SpikingFormer). Accuracy improves as more models are merged, with gains tapering off after five models. (b) PickIt algorithm's performance in fine-tuning Meta-SpikeFormer on DVS128, where the purple star represents the highest accuracy achieved by PickIt, demonstrating superior generalization across distribution shifts. (c) Performance comparison of Model A, Model B, and Model C (PickIt) across two domains (Domain 1: Clipart and Domain 2: Painting), showing how Model C effectively balances accuracy across both domains.}
    \label{fig:exper}
\end{figure*}

Fig.~\ref{fig:exper}(a) shows the results of three models with different architectures pre-trained on ImageNet and fine-tuned on CIFAR-100. As illustrated in the figure, accuracy increases with the number of models. However, once the number of models exceeds 5, the accuracy improvement slows down and tends to saturate. 
This is consistent with the greedy acceptance rule in Eq.~(\ref{eq:intra_domain_merge}): as the pool grows, newly added models become increasingly redundant, so gains naturally saturate.
Fig.~\ref{fig:exper}(b) illustrates the performance of the PickIt algorithm in comparison to individual models with various hyperparameters and initialization models when fine-tuning Meta-SpikeFormer on the DVS 128 dataset. The purple star, representing the PickIt model, achieves the highest DVS128 accuracy at 98.61\% and the highest average accuracy on distribution shifts at 93.2\%.  The spread of green diamonds indicates variability in the accuracy of individual models due to different hyperparameters. While some individual models perform well, others do not, showing inconsistency. The average accuracy on distribution shifts is a critical measure of how well a model generalizes to different data distributions. The PickIt model’s superior performance in this aspect indicates its enhanced generalization capability, making it more robust against variations in data.

Fig.~\ref{fig:exper}(c) shows the results of SEW-ResNet, pre-trained on the ImageNet dataset and then fine-tuned on the Clipart (Domain1) and Painting (Domain2) domains, with additional domain results available in the supplementary material. As illustrated, Model A (fine-tuned on Domain 1) excels in Domain 1 but underperforms in Domain 2, whereas Model B (fine-tuned on Domain 2) shows the opposite trend. Model C, created by merging Models A and B using the PickIt algorithm, balances performance across both domains and achieves higher average accuracy, demonstrating improved generalization across different data distributions.



\subsubsection{Intra-Domain Fusion}

\begin{wraptable}{r}{0.46\linewidth}
\vspace{-20pt}
\centering
\caption{Intra-domain fusion performance on CIFAR-10 using SPE fine-tuned models.}
\label{tab:intra_domain_fusion}
\setlength{\tabcolsep}{5.0pt}
\renewcommand{\arraystretch}{1.05}
\small
\begin{tabular}{@{}lc@{}}
\toprule
Method & CIFAR-10 \\
\midrule
Best Individual SPE & 95.14 \\
Average of Top 5 SPE & 95.17 \\
\textbf{PickIt-Fused SPE (Ours)} & \textbf{95.35} \\
\bottomrule
\end{tabular}
\vspace{-8pt}
\end{wraptable}

We evaluate whether fusing multiple SPE-tuned models for the same task yields consistent gains over selecting the best run. As shown in Tab.~\ref{tab:intra_domain_fusion}, PickIt improves CIFAR-10 accuracy from 95.14 (best individual SPE) to 95.35, suggesting that greedy conflict-filtered delta pooling can consolidate complementary updates within a domain.

\subsubsection{Cross-Domain Fusion}

\begin{table*}[h]
    \centering
    \caption{Cross-Domain Fusion Performance on DomainNet Subsets.}
    \label{tab:cross_domain_fusion}
    \begin{tabular}{@{}lccccc@{}}
    \toprule
    Method                              & Clipart & Painting & Real & Sketch& Average \\
    \midrule
    SPE fine-tuned on Clipart only      & \textbf{85.21}    & 45.13              & 58.35          & 49.66            & 59.59             \\
    SPE fine-tuned on Painting only     & 48.92             & \textbf{78.58}     & 55.84          & 52.15            & 58.87             \\
    SPE fine-tuned on Real only         & 59.14             & 52.37              & \textbf{81.72} & 56.40            & 62.41             \\
    SPE fine-tuned on Sketch only       & 51.79             & 55.00              & 59.89          & \textbf{79.23}   & 61.48             \\
    \midrule
    \textbf{PickIt-Fused SPE (Clipart + Painting)} & 80.50             & 76.18              & -              & -                & \textbf{78.34}    \\ 
    \textbf{PickIt-Fused SPE (Real + Sketch)}      & -                 & -                  & 80.10          & 77.55            & \textbf{78.83}    \\ 
    \textbf{PickIt-Fused SPE (All 4 Domains)}      & 78.90             & 75.80              & 79.55          & 76.10            & \textbf{77.59}    \\ 
    \bottomrule
    \end{tabular}
\end{table*}

As shown in Tab.~\ref{tab:cross_domain_fusion}, we evaluate cross-domain fusion on DomainNet by first constructing multiple SPE experts fine-tuned on different source domains (Clipart, Painting, Real, and Sketch).
These single-domain experts exhibit strong specialization: each expert performs best on its own training domain but shows pronounced degradation on other domains, indicating limited cross-domain generalization.
We then apply PickIt’s cross-domain fusion to merge pairs of domains (Clipart+Painting, Real+Sketch) and also all four domains into a single model.
Across settings, the fused model achieves a substantially more balanced accuracy profile over the fused domains, improving the average accuracy relative to naive reliance on a single specialized expert.

These gains are consistent with the design of our fusion pipeline.
First, parameter alignment is essential to establish a shared functional layout before merging; without alignment, the fused model suffers destructive interference due to permutation mismatch.
Second, conflict-filtered delta merging aggregates task-relevant updates while suppressing conflicting coordinates, improving stability compared to naive interpolation.
Finally, spike-stable calibration mitigates distributional shifts in activation scale that would otherwise collapse membrane potential variance and reduce firing activity.
Importantly, the result of PickIt is a single merged checkpoint for deployment, so the improved cross-domain generalization comes with no architectural inference overhead.

\subsection{Ablation Studies}

\subsubsection{SPE Components and Selection}

\begin{table}
    \centering
    \caption{SPE component and selection ablations on SEW-ResNet/CIFAR-10.}
    \label{tab:spe_ablations_wrapped}
    \begin{tabular}{@{}llc@{}}
    \toprule
    Method / Setting             & Parameter Selection Rule      & Acc.\,(\%) \\
    \midrule
    \textbf{SPE (Ours, Full)}          & Smallest Magnitude ($\theta_t$) & \textbf{95.19} \\
    SPE \textit{w/o} $L_{\text{rank}}$ & Smallest Magnitude ($\theta_t$) & 94.87 \\
    SPE \textit{w/o} PPA               & Smallest Magnitude ($\theta_t$) & 94.91 \\
    SPE (Random)                       & Random                           & 90.13 \\
    SPE (Largest Magnitude)            & Largest Magnitude                & 92.56 \\
    Traditional SFT Baseline           & Mask Size Matched to SPE         & 95.08 \\
    \bottomrule
    \end{tabular}
\end{table}

To quantify the contribution of each component in SPE, we performed ablation studies on the nuclear-norm regularizer ($L_{\text{rank}}$) and the PPA schedule. We further benchmarked our low-magnitude parameter selection strategy against random and largest-magnitude selection heuristics under an identical parameter budget. 
Tab.~\ref{tab:spe_ablations_wrapped} summarises the results. Removing $L_{\text{rank}}$ or the PPA schedule degrades accuracy by 0.32 and 0.28 percentage points, respectively, supporting their contributions to adaptation accuracy. More critically, substituting our small-magnitude selection with random or largest-magnitude rules leads to drops of 2.63--5.06 percentage points. This suggests that small-magnitude weights are useful candidates for adaptation. While SPE approaches full fine-tuning accuracy, it drastically reduces the GPU memory footprint. This is attributed to our unstructured backpropagation implementation (Sec.~\ref{sec:spe}), which stores gradients exclusively for the sparse trainable subset rather than the full tensor; backward-workspace differences also contribute (Appendix~\ref{app:memory_breakdown}).

\subsubsection{PickIt Alignment and Calibration}
\begin{table}[t]
    \centering
    \caption{Ablation of PickIt Cross-Domain Components on DomainNet Fusion (Clipart \& Painting).}
    \label{tab:pickit_cross_ablation_wrapped}
    \begin{tabular}{@{}lcc@{}}
    \toprule
    Fusion Method                      & Clipart Acc.\,(\%) & Painting Acc.\,(\%) \\
    \midrule
    \textbf{PickIt-Fused SPE (Full)}   & \textbf{80.53} & \textbf{76.19} \\
    \textit{w/o} Parameter Alignment   & 65.21 & 68.57 \\
    \textit{w/o} Variance Correction   & 78.14 & 74.52 \\
    \bottomrule
    \end{tabular}
\end{table}

As shown in Tab.~\ref{tab:pickit_cross_ablation_wrapped}, ablating the parameter-alignment stage---which enforces a shared functional layout before weight-space merging---leads to dramatic accuracy decreases of 15.32 and 7.62 percentage points, respectively. This suggests that na\"ively fusing unaligned subnetworks introduces destructive interference. In contrast, disabling the subsequent variance-correction step results in smaller (1.67--2.39 point) losses, indicating that statistical matching refines but does not solely enable cross-domain transfer. Sensitivity to the mixing coefficient $\alpha$ is reported in Appendix Tab.~\ref{tab:pickit_alpha_sensitivity}.

\section{Conclusion}
\label{sec:conclusion}

We presented Spike-SFT, a two-stage framework for efficient adaptation and checkpoint fusion in pre-trained SNNs. SPE exploits the concentration of near-zero weights in spike-driven backbones and re-parameterizes the selected coordinates as sparse trainable vectors, reducing parameter-side gradient and optimizer-state memory while preserving accuracy close to full fine-tuning. PickIt then merges multiple SPE-adapted checkpoints in weight space through conflict-filtered delta aggregation, with alignment and spike-statistics calibration for cross-domain fusion. Experiments across static-image, event-stream, and DomainNet settings show that Spike-SFT provides a favorable accuracy--cost trade-off and enables single-checkpoint fusion without additional inference modules. Future work will extend the framework to broader SNN architectures and validate deployment-level energy savings on neuromorphic hardware.

\section{Acknowledgement}

This work was partly supported by Ningbo Key R\&D Program (2025Z047) and Ningbo Major Application Demonstration Program (2025Z199).

\bibliographystyle{unsrt}
\bibliography{references}

\newpage
\appendix

\section{Preliminary}
\subsection{Spike Neuron}
In SNNs, the fundamental computational units are spike neurons. These neurons emit spikes contingent upon reaching a specific threshold, which is a key feature that distinguishes them from traditional artificial neurons. In our study, we utilize Leaky Integrate-and-Fire (LIF) neurons \cite{LIF}, which operate under a biologically inspired mechanism. The dynamics of an LIF neuron can be described by the following equations:
\begin{align}
   U[t] &= V[t-1] + \frac{1}{k_{\tau}}\left(X[t] - (V[t-1]-V_{reset})\right) \label{eq1}, \\
   S[t] &= \mathcal{H}(U[t]-V_{th}) \label{eq2}, \\
   V[t] &= U[t] (1-S[t]) + V_{reset}S[t],  \label{eq3}
\end{align}
here, \( U[t] \) represents the membrane potential at time \( t \), \( V[t-1] \) is the membrane potential at the previous time step, and \( X[t] \) is the input at time \( t \). The parameters \( k_{\tau} \), \( V_{th} \), and \( V_{reset} \) signify the decay factor, firing threshold, and reset membrane potential, respectively. The Heaviside step function \( \mathcal{H}(\cdot) \) is used to determine whether the membrane potential has crossed the firing threshold, resulting in a spike output \( S[t] \).

\subsection{Conditional effect of low-magnitude synapses}
\label{app:conditional_synapse}
The bound in Sec.~\ref{sec:motivation} concerns synaptic drive, not a universal guarantee of functional silence. In the LIF model of Eq.~\eqref{eq1}, let $\lambda=1-1/k_{\tau}\in[0,1)$ and remove a single synapse $w_{ij}$, holding other inputs and presynaptic spikes fixed. Until a spike/reset decision differs between the reference and perturbed trajectories, the resulting pre-reset membrane-potential perturbation obeys
\begin{equation}
 |\delta U_i[t]|\le \frac{|w_{ij}|}{k_{\tau}}\sum_{k=1}^{t}\lambda^{t-k}x_j[k]
 \le \frac{|w_{ij}|(1-\lambda^t)}{k_{\tau}(1-\lambda)}.
 \label{eq:conditional_synapse}
\end{equation}
A shared reset can only reduce this bound. If the right-hand side is smaller than the reference threshold margin $|U_i^{(0)}[t]-V_{\mathrm{th}}|$ at every step, identical spike decisions follow by induction, under these fixed-input assumptions. This is a sufficient, not necessary, condition. The perturbations of multiple modified synapses can accumulate, so weight magnitude alone does not establish synaptic silence. SPE uses it as a low-cost selection proxy without requiring membrane traces or gradient saliency.

\subsection{Permutation invariance}
In typical neural architectures, neurons within each layer can be rearranged without altering the network's functionality; this characteristic is known as permutation invariance. In a basic feedforward network, this implies that the L-th weight matrix can be replaced by \( P W_L \), and the $(L+1)_{th}$ weight matrix by \( W_{L+1} P^{-1} \), without affecting the network's output. Consequently, even if two networks, \( \theta_1 \) and \( \theta_2 \), have learned the same functional set of neurons at each layer, these neurons might still be permuted or misaligned in different ways across the layers.

\subsection{Variance Problem Definition}
\label{Variance Problem Definition}

The variance problem occurs when two networks, even if functionally identical, exhibit a correlation between aligned units that is less than 1. Typically, for aligned networks, the correlation \( \text{corr}(X_1, X_2) \) often significantly below 1 (e.g., around 0.4 in our setting). When considering a midpoint interpolated network (i.e., \( \alpha = 0.5 \)), the variance of a unit \( X_\alpha \) in the interpolated network is given by:
\begin{align}
    \text{Var}(X_\alpha) = \frac{\text{Var}(X_1) + \text{Var}(X_2) + 2\text{Cov}(X_1, X_2)}{4}.
\end{align}
This can be further expressed as:
\begin{align}
    \text{Var}(X_\alpha) = \left(\frac{\text{std}(X_1) + \text{std}(X_2)}{2}\right)^2 - \notag \frac{(1 - \text{corr}(X_1, X_2))}{2} \cdot \text{std}(X_1) \cdot \text{std}(X_2)
\end{align}
Given that \( \text{std}(X_1) \approx \text{std}(X_2) \), this simplifies to:
\begin{align}
    \text{Var}(X_\alpha) = (0.5 + 0.5 \cdot \text{corr}(X_1, X_2)) \cdot \text{Var}(X_1),
\end{align}
with \( \text{corr}(X_1, X_2) \approx 0.4 \), this results in:
\begin{align}
    \text{Var}(X_\alpha) = 0.7 \cdot \text{Var}(X_1),
\end{align}
this represents a 30\% reduction in variance compared to the original network. This variance reduction, or 'variance collapse,' can become more pronounced in deeper layers of the network, leading to decreased model performance.

\begin{figure*}[t]
    \centering
    \includegraphics[width=\linewidth]{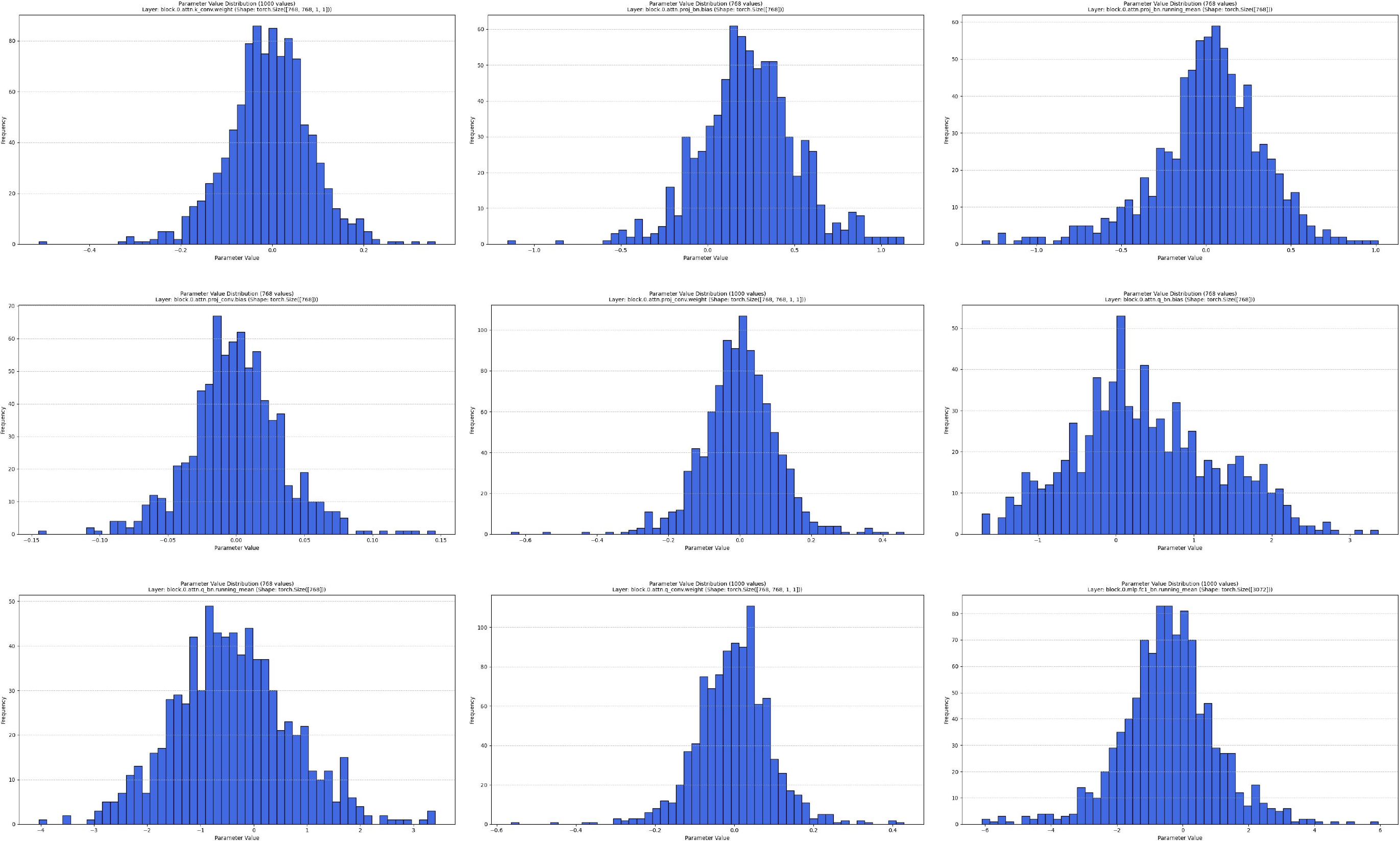}
    \caption{Weight distributions of Spike-Driven Transformer. Histograms across various layers illustrate that the parameter values are approximately distributed following a Gaussian function, with a significant concentration around zero.}
    \label{fig:zhengtai}
\end{figure*}

\section{Additional Experiments}
\label{sec:app_experiments}

\begin{table*}[h]
\centering
\caption{SPE Sensitivity to Threshold $\theta_t$ on CIFAR-10 Fine-tuning (SEW-ResNet, $\lambda_{\text{rank}}$ fixed).}
\label{tab:spe_theta_sensitivity}
\scalebox{0.9}{
\begin{tabular}{@{}lccc@{}}
\toprule
Threshold $\theta_t$ & Trainable Params (\%) & CIFAR-10 Acc. (\%) & GPU Memory (GB) \\
\midrule
Small ($10^{-4}$)    & 1.00                  & 94.50             & \textbf{5.0}    \\ 
Medium (Our Setting) & 5.00                  & \textbf{95.15}    & 5.8             \\ 
Large ($10^{-2}$)    & 15.00                 & 95.05             & 7.1             \\ 
\bottomrule
\end{tabular}
} 
\end{table*}

\subsection{Datasets}
We utilize a diverse range of benchmark datasets to assess Spike-SFT under various conditions. For standard image classification and intra-domain fine-tuning evaluation, we use CIFAR-10 \cite{cifar}, CIFAR-100 \cite{cifar}, and ImageNet subsets. To evaluate performance on event-stream data and Spike-driven SNNs, we employ DVS-CIFAR10 \cite{dvscifar10} and DVS128 Gesture \cite{dvs128}. For cross-domain fusion experiments, we leverage the DomainNet dataset \cite{domainnet}, comprising images from distinct domains (e.g., Clipart, Painting, Real, Sketch), which allows us to train models on different source domains and evaluate their fusion.

\subsection{Architectures}
To demonstrate the broad applicability of Spike-SFT, we conduct experiments on several state-of-the-art spike-driven SNN architectures. This includes variants of Spiking Residual Networks, such as SEW-ResNet \cite{sew}, and Spiking Transformers \cite{spikformer, spikedriven}, which have shown competitive performance on complex vision tasks. We utilize pre-trained checkpoints of these architectures obtained from publicly available sources or trained following established protocols.

\subsection{Training Details}
Unless stated otherwise, we keep the same simulation steps $T$ as the pre-trained checkpoint and train with AdamW (cosine LR schedule).
We report the best validation checkpoint for each run.
For SPE, we set the trainable ratio $p$ (reported in Tab.~\ref{tab:extended_comparison}), use layer-wise bottom-$p$ magnitude selection (Eq.~\ref{eq:layerwise_quantile}), apply PPA once at $t=\gamma T_{\text{train}}$ (default $\gamma=0.5$), and use a fixed rank-regularization weight $\eta$.
For PickIt, we use task deltas relative to the same $W_0$, apply conflict filtering with a fixed top-$\tau$ ratio and majority threshold $\kappa$, and perform cross-domain alignment/calibration on a small calibration split $\mathcal{D}_{cal}$ (a small subset of training data).

\subsection{Baselines}
We compare Spike-SFT against several relevant baselines to highlight its advantages:
\begin{itemize}
    \item \textbf{Full Fine-Tuning (FFT):} Fine-tuning all parameters of the pre-trained SNN. This represents the performance upper bound but is computationally expensive.
    \item \textbf{SNN LoRA:} We adapt the standard LoRA method \cite{hu2021lora} for SNNs, applying low-rank updates to weight matrices in selected layers. We test with varying ranks to find a competitive configuration.
    \item \textbf{SNN Adapter:} We adapt Adapter-based tuning \cite{houlsby2019parameter} by inserting trainable adapter modules into the SNN architecture.
    \item \textbf{Traditional Selective Fine-Tuning (SFT):} We implement baseline SFT methods for SNNs, including:
    \begin{itemize}
        \item \textit{Random SFT:} Randomly selecting a fixed percentage of parameters to fine-tune.
        \item \textit{Magnitude SFT (Largest):} Selecting parameters with the largest absolute values for fine-tuning.
    \end{itemize}
    These SFT baselines are implemented using a standard masking approach that requires computing gradients for all parameters, serving as a comparison for SPE's unstructured backpropagation memory efficiency.
\end{itemize}
We also evaluate the performance of the individual SPE fine-tuned models (Stage 1 in isolation) before the fusion stage to specifically assess SPE's efficiency and effectiveness as a standalone fine-tuning method compared to other baselines.

\subsection{Evaluation Metrics}
We employ the following metrics to evaluate model performance and efficiency:
\begin{itemize}
    \item \textbf{Accuracy:} Top-1 or Top-5 classification accuracy on the respective test sets.
    \item \textbf{Average Accuracy (for Cross-Domain):} Mean accuracy across multiple source or target domains.
    \item \textbf{Trainable Parameters:} The number of parameters updated during fine-tuning, reported as a percentage of the total model parameters.
    \item \textbf{Training Time:} Run-level wall-clock time in minutes (not per-iteration latency).
    \item \textbf{GPU Memory Usage:} Peak GPU memory allocated during fine-tuning, measured in Gigabytes (GB). This is crucial for evaluating the efficiency of the unstructured backpropagation.
\end{itemize}

\subsection{Implementation Details}
We implement Spike-SFT in PyTorch with surrogate-gradient BPTT. In Stage~1 (SPE), we store the selected trainable coordinates as an index set (or boolean mask) and re-parameterize the trainable subset as a flat vector $v$. During the forward pass, the full weight tensor is reconstructed on-the-fly by scattering $v$ into the masked positions and keeping the remaining weights frozen. Autograd therefore tracks gradients only for $v$, and optimizer states are allocated only for $v$ rather than for the full dense tensor, which yields the memory savings reported in Tab.~\ref{tab:extended_comparison}. The progressive parameter adjustment (PPA) schedule updates the index set between training phases based on the current weight magnitudes; when the set changes, $v$ is refreshed from the corresponding coordinates of the current model weights.

Stage~2 (PickIt) is applied offline to saved SPE checkpoints. We load the checkpoints, form task deltas relative to the shared initialization $W_0$, and perform greedy fusion using the conflict-filtered merger in Eq.~(\ref{eq:cf_merge}). For cross-domain fusion, we additionally align parameters before merging (Sec.~\ref{sec:pickit_fusion}) and then apply spike-statistics calibration (Eq.~(\ref{eq:variance_correction})) to stabilize membrane potential scales. The final output is a single merged checkpoint for deployment, with no additional inference-time modules.

Tab.~\ref{tab:spe_theta_sensitivity} explores the sensitivity of SPE to the selection threshold $\theta_t$, which governs the percentage of trainable parameters. Smaller thresholds select fewer parameters and reduce memory but may slightly reduce accuracy due to insufficient adaptation capacity. Larger thresholds increase trainable parameters and memory, while accuracy gains saturate, suggesting diminishing returns from activating less informative coordinates. The medium threshold used in our main experiments provides a strong accuracy--efficiency trade-off.

\subsection{PickIt Cross-Domain Sensitivity to $\alpha$}
\label{app:pickit_alpha}
\begin{table*}[ht]
\centering
\caption{PickIt Cross-Domain Sensitivity to Interpolation Coefficient $\alpha$ (Clipart + Painting).}
\label{tab:pickit_alpha_sensitivity}
\scalebox{0.85}{
\begin{tabular}{@{}lccc@{}}
\toprule
Interpolation $\alpha$ & Clipart Acc. (\%) & Painting Acc. (\%) & Average Acc. (\%) \\
\midrule
0.0 (Model B only)     & 48.90             & \textbf{78.55}     & 63.73             \\
0.2                    & 72.10             & 77.00              & 74.55             \\
0.5                    & \textbf{80.50}    & 76.15              & \textbf{78.33}    \\ 
0.8                    & 84.00             & 65.30              & 74.65             \\
1.0 (Model A only)     & \textbf{85.20}    & 45.10              & 65.15             \\
\bottomrule
\end{tabular}
} 
\end{table*}

Tab.~\ref{tab:pickit_alpha_sensitivity} investigates the sensitivity of cross-domain fusion performance to the interpolation coefficient $\alpha$. When $\alpha=0.0$ or $\alpha=1.0$, the performance reflects that of the individual domain-specific SPE-tuned models on the two domains (high on their own training domain, low on the other). Intermediate values of $\alpha$ show improved accuracy on the "other" domain, balancing the performance. The highest average accuracy is achieved at $\alpha=0.5$, demonstrating that combining the aligned weight spaces effectively consolidates the distinct domain knowledge captured by the individual SPE-tuned models.
\section{Additional Experimental Results and Implementation Analysis}
\label{app:additional_results}
We provide supplementary analyses of training efficiency, model fusion,
dense prediction, and spiking activity to complement the main results.

\paragraph{Aggregate accuracy--efficiency trade-off.}
Across 24 backbone--dataset combinations, mean accuracies are
88.32\% for SPE, 88.41\% for FFT, 87.94\% for SNN LoRA, and 87.79\%
for SNN Adapter. Averaging the within-backbone relative savings over six
backbones, SPE reduced training time by 41.9\% and peak memory by 50.6\%
versus FFT, 32.1\% and 16.4\% versus SNN LoRA, and 27.1\% and 27.4\%
versus SNN Adapter. In the implementation schedule, the initial
mask is constructed once, PPA occurs once, truncated SVD is periodic,
and weight scatter runs each forward pass. 
\subsection{Peak GPU memory and training-cost attribution}
\label{app:memory_breakdown}
For a representative SEW-ResNet setting, FFT and SPE were
profiled under matched conditions. Table~\ref{tab:memory_profile}
separates persistent parameter-side storage, BPTT state, and backward workspaces.
\begin{table}[ht]
\centering\small
\caption{Matched peak-allocated GPU memory breakdown (GB). The categories describe measured memory rather than theoretical bounds.}
\label{tab:memory_profile}
\begin{tabular}{@{}lrr@{}}\toprule
Component & FFT & SPE \\\midrule
Dense weights and model buffers & 0.046 & 0.047 \\
Persistent gradients & 0.045 & 0.003 \\
AdamW moments & 0.090 & 0.005 \\
Active indices and PPA metadata & 0.000 & 0.016 \\
\midrule
Persistent parameter-side subtotal & 0.181 & 0.071 \\
BPTT membrane and spike states & 3.020 & 3.000 \\
Weight-reconstruction temporaries & 0.000 & 0.170 \\
Saved tensors and backward workspaces & 7.279 & 2.099 \\
\midrule
\textbf{Peak allocated memory} & \textbf{10.480} & \textbf{5.340} \\\bottomrule
\end{tabular}
\end{table}
Of the 5.140\,GB reduction in peak allocated GPU memory, 0.110\,GB comes
from persistent parameter-side storage. Most savings arise from saved tensors
and backward workspaces, while BPTT membrane and spike states remain near
3\,GB. Table~\ref{tab:extended_comparison} reports full-run wall-clock
time and peak allocated GPU memory.

\subsection{Comparison with existing weight-space mergers}
\label{app:merger_baselines}
Table~\ref{tab:merger_comparison} presents matched-pool comparisons
with standard training-free mergers, using the same SPE expert pools without
additional fusion-time training. Dashes denote unreported results.
\begin{table}[ht]
\centering\small
\caption{Fusion accuracy (\%) using matched SPE expert pools. DomainNet columns report average accuracies over the named domains.}
\label{tab:merger_comparison}
\setlength{\tabcolsep}{4pt}
\begin{tabular}{@{}lrrrr@{}}\toprule
Merger & CIFAR-10 & Clip.+Paint. & Real+Sketch & All four \\\midrule
Best individual SPE & 95.14 & -- & -- & -- \\
Average of top five SPE & 95.17 & -- & -- & -- \\
Uniform Soup & 95.19 & 75.40 & 76.20 & 74.60 \\
Task Arithmetic & 95.22 & 76.00 & 76.80 & 75.30 \\
ZipIt & 95.24 & -- & -- & 75.60 \\
Git Re-Basin & 95.26 & -- & -- & 75.80 \\
TIES & 95.27 & 77.10 & 77.60 & 76.10 \\
DARE+TIES & 95.30 & 77.50 & 78.00 & 76.50 \\
\textbf{PickIt} & \textbf{95.35} & \textbf{78.33} & \textbf{78.83} & \textbf{77.59} \\\bottomrule
\end{tabular}
\end{table}
PickIt improves on DARE+TIES by 0.05 percentage points on CIFAR-10
and by 0.83, 0.83, and 1.09 points in the three cross-domain settings,
respectively.

\subsection{Dense prediction and spiking activity}
\label{app:coco_results}
We further evaluate COCO dense prediction using a pretrained spiking backbone in a Mask R-CNN pipeline with
identical heads. Table~\ref{tab:coco_benchmark} summarizes the results.
\begin{table}[ht]
\centering\small
\caption{COCO detection and instance segmentation. Costs are relative to FFT in this setting.}
\label{tab:coco_benchmark}
\begin{tabular}{@{}lrrrrr@{}}\toprule
Method & Box AP & Mask AP & Trainable & Time & Peak memory \\\midrule
FFT & 41.6 & 36.8 & 100\% & $1.00\times$ & $1.00\times$ \\
SNN LoRA & 40.9 & 36.1 & $\sim$6\% & $0.91\times$ & $0.89\times$ \\
\textbf{SPE} & \textbf{41.3} & \textbf{36.5} & $\sim$5\% & $\mathbf{0.82\times}$ & $\mathbf{0.85\times}$ \\\bottomrule
\end{tabular}
\end{table}
We also measure firing activity on SEW-ResNet/CIFAR-10
with unchanged architecture and simulation steps:
\begin{table}[ht]
\centering\small
\caption{Firing activity and proxy synaptic operations (SOPs), normalized to FFT.}
\label{tab:spike_activity}
\begin{tabular}{@{}lrr@{}}\toprule
Method & Mean firing rate & Relative SOPs \\\midrule
FFT & 0.121 & 1.00 \\
SNN LoRA & 0.118 & 0.98 \\
SPE & 0.124 & 1.04 \\\bottomrule
\end{tabular}
\end{table}
SPE retains the original inference architecture; its SOP proxy is 1.04$\times$
that of FFT in this setting. Inference energy additionally depends on the
resulting spike activity and deployment hardware.

\subsection{Representative repeated-run results and selection scope}
\label{app:seed_results}
Three-seed accuracy (mean $\pm$ standard deviation) is summarized
for two adaptation settings:
\begin{table}[ht]
\centering\small
\caption{Accuracy (\%, mean $\pm$ SD over three seeds).}
\label{tab:repeated_runs}
\begin{tabular}{@{}lccc@{}}\toprule
Setting & FFT & SNN LoRA & SPE \\\midrule
SEW-ResNet / CIFAR-10 & $95.21\pm0.07$ & $94.84\pm0.09$ & $95.17\pm0.05$ \\
Spikformer v2 / CIFAR-100 & $86.18\pm0.08$ & $85.57\pm0.11$ & $86.07\pm0.06$ \\\bottomrule
\end{tabular}
\end{table}
Under the matched parameter budget on SEW-ResNet/CIFAR-10,
bottom-magnitude selection attains 95.19\% accuracy, versus 92.56\%
for largest-magnitude selection and 90.13\% for random selection.
The three-seed results above summarize adaptation-run variability for the
two reported settings.

\subsection{Fusion Implementation Details}
\label{app:merge_math_notes}
\paragraph{Sign election and sparse supports.}
Equation~\eqref{eq:cf_merge} uses sign-consistent averaging with
$C_j=M_j\odot\mathbf{1}[s\neq0,\mathrm{sign}(\Delta_j)=s]$.
Weighted sign votes elect $s$, and only matching updates contribute to
both the weighted numerator and denominator. Tied votes or empty eligible
supports yield zero-valued updates. For two positive-weight experts,
$\kappa=\lceil2/2\rceil=1$ makes $M_{\mathrm{cons}}$ the union of
supports; sign filtering resolves opposing updates.
The expert pool $\mathcal S$ contains positive-weight experts, including
the candidate under test. If fewer than $\tau d$ coordinates of a delta
are nonzero, top-$\tau$ trimming may retain all its nonzero values.
With a single active expert, PickIt returns its untrimmed delta, giving
the $\alpha=0,1$ endpoints in Table~\ref{tab:pickit_alpha_sensitivity}.

\paragraph{Permutation-compatible alignment.}
The whole-network permutation $\Pi$ relabels adjacent channels and
associated neuron parameters consistently. Relative to the common base
$W_0$, the aligned delta is
$\Delta_{B'}=\Pi(W_0+\Delta_B)-W_0
=[\Pi W_0-W_0]+\Pi\Delta_B$, which can have dense support.
For compatible feedforward layers,
$W_\ell'=\Pi_\ell W_\ell\Pi_{\ell-1}^{\top}$ and
$b_\ell'=\Pi_\ell b_\ell$; the same channel permutation applies to
thresholds, reset parameters, and recurrent states, with consistent
permutations across residual branches.

\paragraph{Spike-statistics calibration.}
Equation~\eqref{eq:variance_correction} matches the variance of the
linear pre-activation surrogate
$\alpha X_A+(1-\alpha)X_{B'}$.
After the nonlinear sparse-delta merge in Eq.~\eqref{eq:cf_merge},
$\beta$ provides approximate moment matching. For compatible affine
pre-activations $X=Wx+b$, fixed calibration factors can be absorbed
offline through $(W,b)\mapsto(\beta W,\beta b)$, with corresponding
handling of neuron dynamics and reset states. This retains the single
checkpoint and avoids an added inference module. Near-zero surrogate
variances are clamped to stabilize the scale computation.

\section{Discussion}
\subsection{Limitations}
\label{sec:limitations}
Our primary evaluation focuses on classification and spike-driven backbones, with an additional COCO dense-prediction experiment; fusion assumes identical architectures and compatible checkpoints. PPA controls simultaneous trainability, not the union of modified coordinates; alignment may increase the support of deltas relative to the original initialization. Conflict-filtered merging excludes opposing-sign magnitudes, while calibration remains a heuristic rather than a guarantee for nonlinear SNN dynamics.
We report training time and memory, not deployment energy. Fusion comparisons use fixed expert pools and do not estimate across-pool variability.

\paragraph{Potential societal impacts.}
Reducing SNN adaptation resources may lower barriers to reuse of pretrained
models, but the measured 4\% SOP proxy increase for SPE relative to FFT
shows that lower training cost does not imply lower inference energy.
Actual hardware energy and deployment impacts remain unmeasured.

\subsection{Future Work}
\label{sec:future_work}

Building upon the Spike-SFT framework, several avenues for future research emerge. We plan to conduct a more rigorous theoretical analysis into the role and behavior of small-magnitude parameters in spike-driven SNNs to solidify the foundation of the SPE stage. Exploring alternative or dynamic criteria for parameter selection beyond simple magnitude, potentially incorporating gradient information or network connectivity analysis, could further enhance SPE's effectiveness. We also aim to apply the Spike-SFT framework to a wider range of SNN tasks and architectures, including recurrent SNNs and SNNs for graph-structured data, and investigate its applicability in resource-constrained deployment scenarios. Further development of the PickIt fusion stage could involve exploring more sophisticated SNN-specific merging or averaging techniques that explicitly account for spike dynamics, or developing methods to fuse models with minor architectural variations.


\newpage
\section*{NeurIPS Paper Checklist}

\begin{enumerate}

\item {\bf Claims}
    \item[] Question: Do the main claims made in the abstract and introduction accurately reflect the paper's contributions and scope?
    \item[] Answer: \answerYes{}
\item[] Justification: The abstract and introduction state the paper's scope as efficient adaptation and weight-space fusion for pre-trained SNNs, and the claims are reflected in the proposed two-stage framework, SPE and PickIt. The experimental section evaluates the same claims through accuracy--cost comparisons, intra-domain fusion, cross-domain fusion, and ablation studies.

\item {\bf Limitations}
    \item[] Question: Does the paper discuss the limitations of the work performed by the authors?
    \item[] Answer: \answerYes{}
\item[] Justification: The paper includes a dedicated limitations discussion. It states that the primary evaluation focuses on classification and spike-driven backbones, with an additional COCO dense-prediction experiment, that PickIt assumes identical architectures and compatible checkpoints, and that efficiency is measured using GPU time and memory rather than direct on-device energy.

\item {\bf Theory assumptions and proofs}
    \item[] Question: For each theoretical result, does the paper provide the full set of assumptions and a complete (and correct) proof?
    \item[] Answer: \answerNA{}
\item[] Justification: The paper presents a conditional LIF perturbation bound rather than a general theorem on synaptic silence; the calibration expression is a moment-matching heuristic, not a formal guarantee for nonlinear merging.

\item {\bf Experimental result reproducibility}
    \item[] Question: Does the paper fully disclose all the information needed to reproduce the main experimental results of the paper to the extent that it affects the main claims and/or conclusions of the paper (regardless of whether the code and data are provided or not)?
    \item[] Answer: \answerNo{}
    \item[] Justification: The manuscript specifies the main algorithmic steps and evaluation datasets, but exact training hyperparameters, calibration settings, and execution commands are not supplied, limiting independent reproduction.


\item {\bf Open access to data and code}
    \item[] Question: Does the paper provide open access to the data and code, with sufficient instructions to faithfully reproduce the main experimental results, as described in supplemental material?
    \item[] Answer: \answerNo{}
\item[] Justification: The paper cites public datasets and describes the principal experimental protocol, but executable code, full training commands, and scripts for all experiments are not included in this submission.


\item {\bf Experimental setting/details}
    \item[] Question: Does the paper specify all the training and test details (e.g., data splits, hyperparameters, how they were chosen, type of optimizer) necessary to understand the results?
    \item[] Answer: \answerNo{}
    \item[] Justification: Datasets, architectures, and broad training procedures are described, but the precise learning rates, batch sizes, seeds, and calibration protocol are not all documented.


\item {\bf Experiment statistical significance}
    \item[] Question: Does the paper report error bars suitably and correctly defined or other appropriate information about the statistical significance of the experiments?
    \item[] Answer: \answerNo{}
    \item[] Justification: The Appendix reports mean and standard deviation over three seeds for two representative adaptation settings. Most fusion and efficiency results remain point estimates without independent model-pool uncertainty, so we do not claim statistical significance for them.


\item {\bf Experiments compute resources}
    \item[] Question: For each experiment, does the paper provide sufficient information on the computer resources (type of compute workers, memory, time of execution) needed to reproduce the experiments?
    \item[] Answer: \answerNo{}
    \item[] Justification: The paper reports training time and peak allocated GPU memory; full per-run hardware specifications, GPU-to-result mappings, and aggregate compute budgets are not included.

    
\item {\bf Code of ethics}
    \item[] Question: Does the research conducted in the paper conform, in every respect, with the NeurIPS Code of Ethics \url{https://neurips.cc/public/EthicsGuidelines}?
    \item[] Answer: \answerYes{}
    \item[] Justification: The work uses standard public vision and event-based benchmarks and proposes an efficient SNN adaptation and model-fusion method. We are not aware of any deviation from the NeurIPS Code of Ethics, and the camera-ready manuscript lists the accepted author team.


\item {\bf Broader impacts}
    \item[] Question: Does the paper discuss both potential positive societal impacts and negative societal impacts of the work performed?
    \item[] Answer: \answerYes{}
    \item[] Justification: The appendix Discussion paragraph on potential societal impacts describes resource-efficiency benefits and the possibility of increased deployment spike activity and energy; hardware energy remains unmeasured.

    
\item {\bf Safeguards}
    \item[] Question: Does the paper describe safeguards that have been put in place for responsible release of data or models that have a high risk for misuse (e.g., pre-trained language models, image generators, or scraped datasets)?
    \item[] Answer: \answerNA{}
    \item[] Justification: The paper does not release high-risk assets such as generative models, scraped personal datasets, or models designed for surveillance or other sensitive applications. Therefore, special release safeguards are not applicable.


\item {\bf Licenses for existing assets}
    \item[] Question: Are the creators or original owners of assets (e.g., code, data, models), used in the paper, properly credited and are the license and terms of use explicitly mentioned and properly respected?
    \item[] Answer: \answerNo{}
    \item[] Justification: The paper credits datasets, architectures, and prior methods, but does not comprehensively enumerate asset licenses and terms of use.


\item {\bf New assets}
    \item[] Question: Are new assets introduced in the paper well documented and is the documentation provided alongside the assets?
    \item[] Answer: \answerNA{}
    \item[] Justification: No new dataset, code artifact, or model checkpoint is distributed as part of this manuscript.


\item {\bf Crowdsourcing and research with human subjects}
    \item[] Question: For crowdsourcing experiments and research with human subjects, does the paper include the full text of instructions given to participants and screenshots, if applicable, as well as details about compensation (if any)? 
    \item[] Answer: \answerNA{}
    \item[] Justification: The paper does not involve crowdsourcing, user studies, data annotation by human participants, or other human-subject experiments.


\item {\bf Institutional review board (IRB) approvals or equivalent for research with human subjects}
    \item[] Question: Does the paper describe potential risks incurred by study participants, whether such risks were disclosed to the subjects, and whether Institutional Review Board (IRB) approvals (or an equivalent approval/review based on the requirements of your country or institution) were obtained?
    \item[] Answer: \answerNA{}
    \item[] Justification: The paper does not involve research with human subjects, so IRB approval or an equivalent institutional review is not applicable.


\item {\bf Declaration of LLM usage}
    \item[] Question: Does the paper describe the usage of LLMs if it is an important, original, or non-standard component of the core methods in this research? Note that if the LLM is used only for writing, editing, or formatting purposes and does \emph{not} impact the core methodology, scientific rigor, or originality of the research, declaration is not required.
    \item[] Answer: \answerNA{}
    \item[] Justification: The core methodology does not involve LLMs as an important, original, or non-standard component. Any use of LLMs for routine writing or editing, if applicable, does not affect the scientific contribution or experimental results.


\end{enumerate}

\end{document}